**DECISION SCIENCES INSTITUTE**

# Ambiguity-Aware AI Auditing: A Risk-Based Governance Framework for Psychiatric Decision Support

Guanghua Wang
Kean University
Email: Guanghua.wang@kean.edu

Hongmin William Du
University of Massachusetts at Boston
Email: Hongmin.Du@umb.edu

Zimeng Lyu
Kean University
Email: zimeng.lyu@kean.edu

Yan Ma
Kean University
Email: yan.ma@kean.edu

## ABSTRACT

Artificial intelligence is increasingly used to support organizational decision making, creating new challenges for governance, accountability, and oversight. Existing evaluation approaches emphasize predictive accuracy but provide limited insight into ambiguity, uncertainty, and audit risk. This study proposes an ambiguity-aware AI auditing framework that integrates multiple evidence perspectives, overlap-aware audit severity, and risk assessment mechanisms. Using psychiatric diagnosis validation as an empirical context, the results show that decision ambiguity is a major driver of audit unreliability and that risk-based auditing can effectively prioritize human review. The findings contribute to AI governance by linking ambiguity, audit risk, and oversight decisions.

KEYWORDS: AI Auditing, AI Governance, Diagnostic Ambiguity, Risk Assessment, Trustworthy AI, Psychiatric Decision Support, Healthcare Analytics

## INTRODUCTION

Artificial intelligence (AI) is increasingly embedded in organizational decision-making processes, transforming how organizations evaluate information, allocate resources, manage risks, and support strategic actions. Recent advances in large language models (LLMs) and machine learning systems have expanded the use of AI across a wide range of decision environments, including healthcare, finance, compliance monitoring, auditing, and risk management (Shool et al., 2025; Li et al., 2025). While these technologies offer significant opportunities for improving decision quality and operational efficiency, they also introduce new governance challenges related to transparency, accountability, reliability, and human oversight (Papagiannidis et al., 2025; Hussein et al., 2026).

A central challenge in AI-assisted decision making is ambiguity. Organizational decisions frequently occur under conditions in which available evidence is incomplete, competing interpretations coexist, and multiple outcomes may be simultaneously plausible. Under such circumstances, AI systems may generate predictions that appear reasonable yet differ substantially from one another. As organizations increasingly rely on AI-generated recommendations, understanding where ambiguity exists and how it affects decision reliability has become an important governance concern.

Recent research on AI governance emphasizes that effective oversight requires more than maximizing predictive accuracy (Palama et al., 2026; Bailo et al., 2026). Decision makers must also understand the uncertainty associated with AI recommendations and identify situations where additional review is warranted. However, most existing AI evaluation approaches focus on aggregate performance metrics and provide limited visibility into ambiguity, uncertainty, or audit risk. Consequently, organizations often lack systematic mechanisms for determining which AI-supported decisions require closer scrutiny and which can be trusted with minimal intervention.

The challenge of ambiguity is particularly evident in psychiatric diagnosis. Unlike many clinical domains that rely on laboratory tests or imaging results, psychiatric assessment is largely based on clinician observations, patient narratives, and subjective symptom interpretation. Overlapping symptoms, comorbid conditions, and evolving diagnostic criteria frequently create multiple plausible diagnostic explanations, making psychiatric diagnosis an appropriate context for studying ambiguity in AI-assisted decision environments (Ryan et al., 2025; Auf et al., 2025a).

The challenges discussed above suggest that AI auditing should extend beyond conventional prediction accuracy and incorporate mechanisms for assessing ambiguity, uncertainty, and audit risk. Figure 1 illustrates the conceptual framework underlying this study. Clinical information containing overlapping symptoms may create diagnostic ambiguity, leading to multiple plausible AI-generated predictions. Rather than evaluating outcomes solely as correct or incorrect, the proposed framework assesses varying levels of diagnostic agreement and uses these signals to support risk-based governance and audit prioritization.

Figure 1. Conceptual Framework of Ambiguity-Aware AI Auditing and Risk-Based Governance

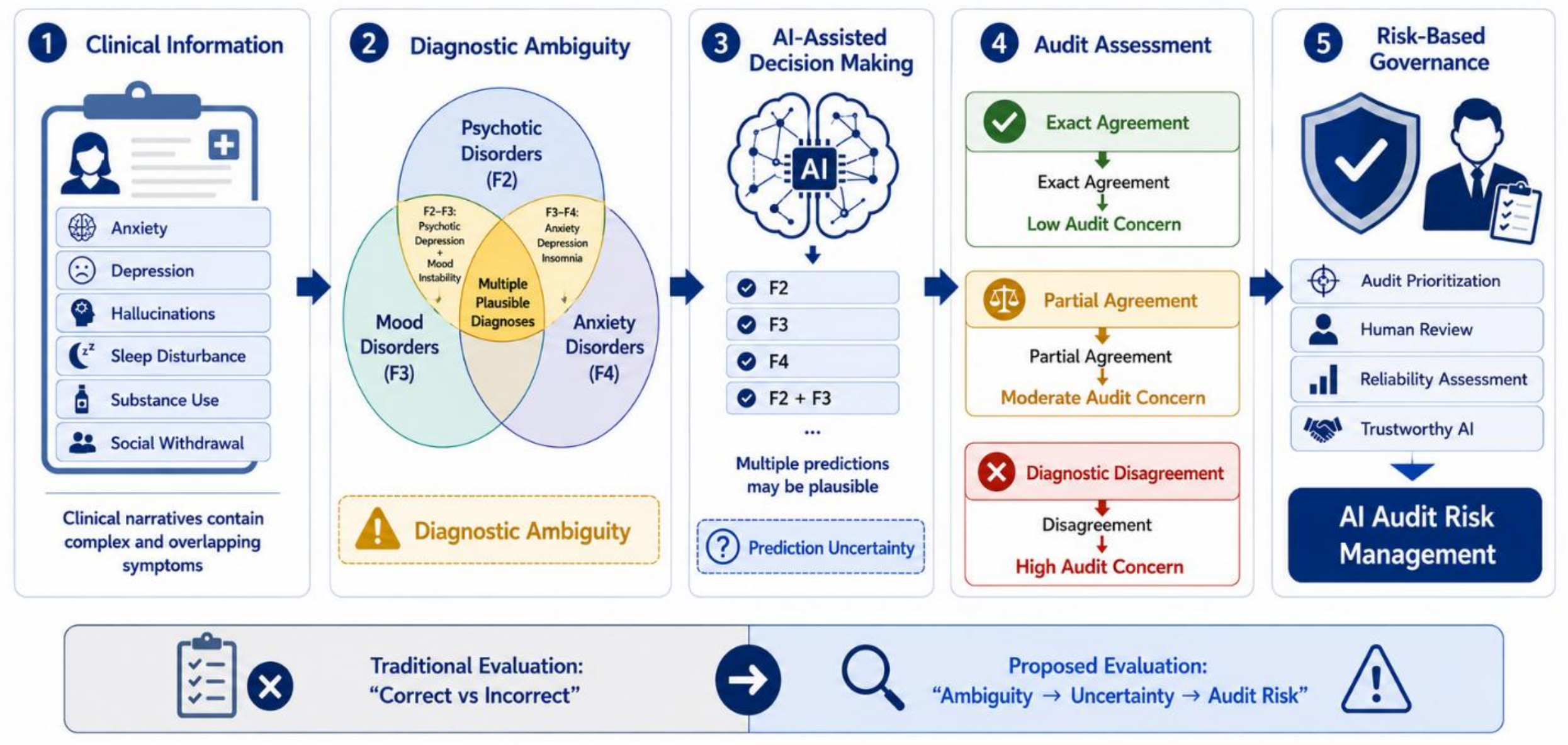

To address these challenges, this study proposes an ambiguity-aware AI auditing framework for psychiatric diagnosis validation. The framework integrates multiple evidence perspectives and introduces overlap-aware audit severity and risk assessment mechanisms to identify decisions that require additional review. Rather than treating all prediction errors equally, the proposed approach characterizes post-hoc audit risk through diagnostic ambiguity, predictive uncertainty, retrieval uncertainty, and diagnostic complexity, enabling more differentiated allocation of oversight resources.

This study contributes to the AI governance and information systems literature in three ways. First, it extends AI auditing research by introducing ambiguity-aware risk assessment as a mechanism for evaluating decision reliability. Second, it proposes a multi-view auditing framework that integrates heterogeneous evidence sources to improve robustness in ambiguous decision environments. Third, it develops a practical risk-based audit prioritization approach that supports more efficient allocation of human oversight resources. Although evaluated in psychiatric diagnosis validation, the proposed framework is intended as a general approach for governing AI-assisted decisions in environments characterized by ambiguity, uncertainty, and competing interpretations.

# THEORETICAL BACKGROUND

## AI Auditing and Algorithmic Governance

As organizations increasingly incorporate AI into operational and strategic decision processes, governance challenges related to accountability, transparency, and decision quality have become increasingly important. Recent research suggests that organizations must develop mechanisms for monitoring and auditing AI-supported decisions to ensure alignment with organizational objectives, regulatory requirements, and stakeholder expectations (Mökander et al., 2024; Papagiannidis et al., 2025).

Algorithmic auditing has emerged as a key governance mechanism for evaluating AI behavior, identifying risks, and monitoring system performance in high-impact decision environments. Prior studies emphasize that effective AI auditing requires more than technical evaluation and should incorporate broader organizational oversight structures, accountability mechanisms, and risk management processes (Raji et al., 2020).

Recent work further suggests that AI auditing should be viewed as a multidimensional process involving technical, procedural, and governance-oriented assessments rather than simple model validation (Mökander & Floridi, 2023). Accordingly, AI governance increasingly focuses on identifying where AI systems are likely to fail, how uncertainty should be managed, and when human oversight becomes necessary (Papagiannidis et al., 2025; Aaronson, 2024).

These developments suggest that AI auditing should not only evaluate predictive outcomes but also assess the reliability and risk characteristics of AI-assisted decisions.

## Organizational Decision Making Under Ambiguity

Decision-making research has long recognized that organizations frequently operate under conditions of ambiguity, where information is incomplete and multiple interpretations of available evidence may be simultaneously plausible (Perrow, 1977). Under such conditions, decision makers often rely on limited information and simplified decision processes, resulting in uncertainty regarding the appropriateness of alternative choices (Simon, 1955).

Recent advances in AI have introduced new opportunities for supporting organizational decision making, but they have not eliminated ambiguity. AI systems may generate recommendations based on incomplete, conflicting, or overlapping evidence, creating uncertainty regarding the reliability of algorithmic outputs. Consequently, recent AI governance research emphasizes the importance of evaluating not only predictive performance but also the uncertainty and risk associated with AI-supported decisions (Batool et al., 2025; Papagiannidis et al., 2025).

Psychiatric diagnosis provides a useful empirical context because it exhibits many characteristics commonly associated with organizational decision making under ambiguity, including incomplete information, competing interpretations, and uncertain outcomes (McLain et al., 2015). Consequently, it offers an appropriate setting for examining how ambiguity influences AI-supported decisions and governance processes (Auf et al., 2025b). This study therefore views diagnostic ambiguity as a specific form of organizational ambiguity and investigates how ambiguity affects AI auditing reliability and risk.

## Multi-View Information Processing for AI-Assisted Decisions

Organizations frequently face decision environments characterized by uncertainty, incomplete information, and competing interpretations. Recent research suggests that effective decision making increasingly depends on the ability to integrate multiple information sources and knowledge representations rather than relying on a single source of evidence. As AI systems become embedded in organizational processes, their value depends not only on predictive capability but also on their ability to synthesize diverse information and support informed decision making (Shrestha et al., 2019; Duan et al., 2025).

Recent studies in AI-assisted decision making emphasize that combining heterogeneous information sources can improve robustness, reduce uncertainty, and enhance decision quality in complex environments (Pan et al., 2025; Purohit et al., 2025). From an information-processing perspective, multiple evidence views may capture complementary aspects of a decision problem, enabling organizations to evaluate alternatives more effectively and reduce reliance on any single source of information.

Within this context, retrieval-augmented generation (RAG) has emerged as a promising approach for incorporating external knowledge into AI-supported decision processes. Rather than relying solely on information encoded in model parameters, RAG systems retrieve relevant evidence from external knowledge repositories and integrate this information during inference, thereby improving contextual grounding, transparency, and decision support capabilities (Sharma, 2025). Recent research suggests that retrieval-augmented approaches can strengthen knowledge-intensive decision processes by connecting AI systems to organizational knowledge assets and domain-specific evidence sources.

Building on this literature, the present study conceptualizes AI auditing as a multi-view information-processing process that combines lexical, semantic, and retrieval-based evidence. Rather than treating predictions as outputs from a single model, the proposed framework evaluates how multiple evidence perspectives collectively influence audit reliability, ambiguity assessment, and risk identification. This perspective aligns AI auditing with broader organizational efforts to improve decision quality through the integration of complementary information sources and governance mechanisms.

## Trustworthy AI and Risk-Based Oversight

The growing deployment of AI systems in organizational settings has intensified interest in trustworthy AI and risk-based governance frameworks. Recent research emphasizes that AI systems should be evaluated not only according to accuracy but also according to accountability, explainability, transparency, and risk exposure (Batool et al., 2025; Murikah et al., 2024).

Several scholars argue that high-risk AI applications require enhanced auditing mechanisms capable of identifying unreliable decisions and supporting targeted human review (Ganapathy, 2024; Riana et al., 2024). Under this perspective, AI governance becomes a process of allocating oversight resources according to decision risk rather than applying uniform review procedures across all cases.

This study extends this line of research by proposing an overlap-aware audit severity framework that distinguishes between exact agreement, partial agreement, and complete disagreement outcomes. Such an approach aligns with emerging calls for uncertainty-aware AI governance mechanisms that support more effective organizational oversight of complex decision systems (Mökander et al., 2025; Papagiannidis et al., 2025).

Collectively, these theoretical perspectives suggest that AI auditing should be understood as a governance process for managing ambiguity, uncertainty, and decision reliability rather than solely as a mechanism for measuring predictive accuracy.

# RESEARCH FRAMEWORK

## Multi-View AI Auditing Under Diagnostic Ambiguity

This study proposes a multi-view AI auditing framework designed to improve the reliability of AI-assisted decision systems operating in ambiguous environments. Traditional auditing approaches typically evaluate predictions using binary notions of correctness, treating outcomes as either correct or incorrect. However, many real-world decision contexts involve overlapping categories, incomplete evidence, and multiple plausible interpretations. Under such conditions, binary evaluation may not adequately characterize decision quality or audit risk.

To address this challenge, the proposed framework conceptualizes AI auditing as a multi-view evidence integration process. Rather than relying on a single predictive perspective, the framework combines multiple evidence sources that capture different aspects of the underlying decision problem. Specifically, three complementary evidence views are incorporated:

- Lexical View: captures explicit linguistic patterns and domain-specific terminology contained in clinical notes.
- Semantic View: captures contextual relationships and latent meanings within clinical narratives.

- Retrieval View: provides external evidence through diagnostically relevant reference information and historical cases.

These evidence views are integrated to generate a final diagnostic prediction. The resulting prediction is subsequently evaluated through ambiguity-aware auditing mechanisms designed to assess reliability and uncertainty.

Figure 2 illustrates the proposed framework. Clinical notes are transformed into multiple evidence representations, integrated through a multi-view prediction process, and subsequently evaluated using ambiguity, audit severity, and risk assessment mechanisms.

Figure 2. Proposed Multi-View Auditing Framework Linking Diagnostic Ambiguity, Audit Severity, and Risk-Based Governance.

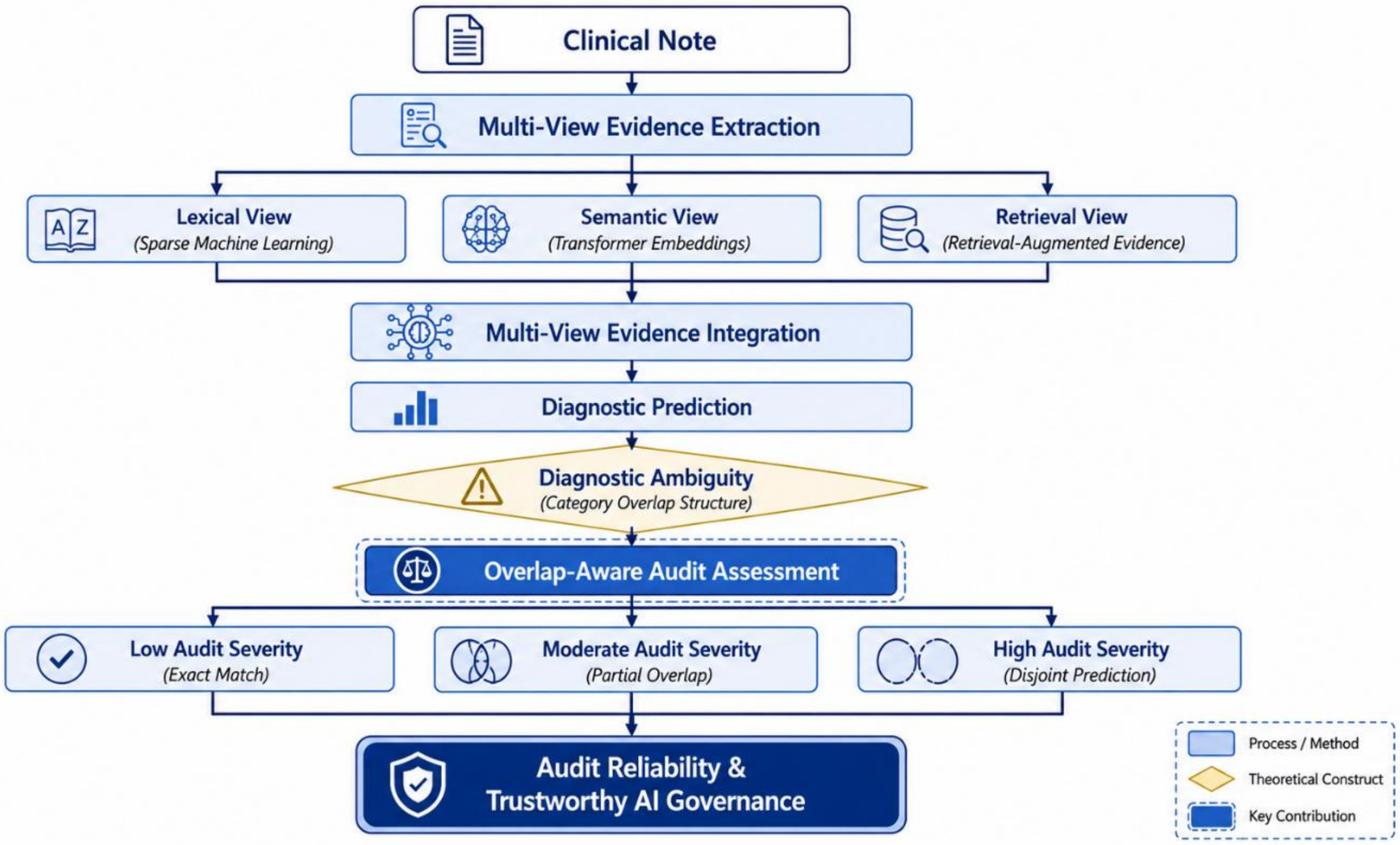

## Diagnostic Ambiguity and Audit Reliability

A central premise of this study is that prediction failures are not randomly distributed throughout the diagnostic space. Instead, errors are expected to concentrate within diagnostically ambiguous regions where multiple categories share overlapping symptoms, contextual indicators, or semantic characteristics.

Examples include overlap between substance-related and psychotic disorders, psychotic and mood disorders, and mood and anxiety disorders. In these situations, multiple diagnoses may be simultaneously plausible, creating uncertainty for both human experts and AI systems.

Consequently, audit reliability is expected to vary according to the ambiguity structure of the decision environment. Cases involving highly ambiguous diagnostic relationships are likely to exhibit lower predictive agreement and greater audit risk than diagnostically distinct cases.

Understanding where ambiguity occurs is therefore critical for evaluating AI-assisted decision quality and identifying situations requiring additional oversight.

## Overlap-Aware Audit Severity

To operationalize audit reliability, this study introduces an overlap-aware audit severity framework. Unlike conventional evaluation approaches that classify outcomes as simply correct or incorrect, the proposed framework recognizes varying degrees of agreement between predicted and observed diagnoses.

Three audit severity levels are defined:

- Low Audit Severity: Exact agreement between predicted and observed diagnoses.
- Moderate Audit Severity: Partial overlap between predicted and observed diagnoses.
- High Audit Severity: Complete disagreement between predicted and observed diagnoses.

This formulation recognizes that decision quality exists on a continuum rather than as a binary state. Particularly in ambiguous environments, partially correct predictions may still provide meaningful information regarding the reliability of AI-supported decisions. From an auditing perspective, severity levels provide a mechanism for prioritizing review effort and allocating oversight resources according to potential decision risk.

## Research Questions

Based on the proposed framework, this study investigates three research questions:

- RQ1: How does diagnostic ambiguity affect AI auditing reliability?
- RQ2: Can multi-view evidence integration improve diagnostic auditing performance relative to single-model and alternative integration approaches?
- RQ3: Can overlap-aware audit severity and risk assessment support more effective audit prioritization?

Collectively, these research questions position AI auditing as a process of managing ambiguity and uncertainty rather than solely maximizing predictive accuracy.

# METHODOLOGY

## Research Setting and Decision-Support Task

This study examines AI-assisted auditing in a decision environment characterized by incomplete information, overlapping categories, and multiple plausible interpretations. Psychiatric diagnosis provides an appropriate empirical setting because clinical decisions frequently depend on narrative evidence and may involve more than one diagnostic category. From a decision-support perspective, the objective is not to replace clinical judgment but to develop an auditing mechanism that assesses whether available clinical information is consistent with documented diagnostic decisions and identifies cases associated with elevated audit concern.

The empirical dataset contains 48,492 psychiatric clinical notes extracted from electronic health records. Each record contains an unstructured clinical narrative, extracted keywords, demographic information, and one or more documented psychiatric diagnostic categories. The decision space consists of ten high-level ICD psychiatric families, F0 through F9. Because multiple diagnostic categories may be associated with the same record, the task is formulated as a multilabel decision problem.

The data were partitioned into training, validation, and test sets using an 80/10/10 split. The training data were used to estimate predictive models and construct the retrieval corpus, the validation data were used for decision-threshold selection, and the test data were reserved for final evaluation. The research design separates the prediction function from the subsequent audit assessment. The first component generates an AI-supported diagnostic assessment from heterogeneous evidence, whereas the second evaluates the reliability, ambiguity, and severity of the resulting decision.

## Multi-View Decision-Support Architecture

The proposed decision-support artifact is based on the premise that no single information representation fully captures the evidence contained in psychiatric narratives. The framework therefore integrates three complementary information views: lexical, semantic, and retrieval-based evidence. These views represent different forms of organizational information processing and are subsequently combined into a unified decision representation.

## Lexical Evidence

The lexical view captures explicit terms and phrase-level patterns that may directly signal particular diagnostic categories. Clinical narratives are combined with extracted keywords and transformed using TF-IDF representations containing both unigram and bigram features. A one-versus-rest linear Support Vector Machine is then trained across the ten diagnostic categories.

Rather than retaining only the SVM's final classification, the model's category-specific decision scores are passed to the integration layer. These scores represent the relative strength of lexical evidence supporting each diagnostic alternative and provide the sparse, terminology-oriented perspective of the audit problem.

## Semantic Evidence

The semantic view captures contextual relationships that are less visible through lexical matching alone. Clinical narratives and associated keywords are encoded using DeBERTa-v3-base. Contextual token representations are aggregated through mean pooling to create a fixed-dimensional representation of each record.

The transformer is used as a semantic representation mechanism rather than as a standalone decision model. This design allows contextual information to complement the lexical evidence while avoiding reliance on a single large language model to make the final audit decision.

## Retrieval-Based Evidence

The retrieval view incorporates case-specific supporting evidence from the retrieval corpus. Each candidate evidence item is encoded using the all-MiniLM-L6-v2 sentence-transformer model. For a given clinical record, cosine similarity provides a semantic relevance score, while keyword overlap measures the extent to which extracted clinical keywords occur within the candidate evidence.

The hybrid retrieval score is defined as:

$$S_{\text{ret},i} = 0.80\, S_{\text{sem},i} + 0.20\, S_{\text{kw},i} \tag{1}$$

where $S_{\text{ret},i}$ is the hybrid retrieval score for case $i$, $S_{\text{sem},i}$ is the semantic similarity score, and $S_{\text{kw},i}$ is the keyword match score.

Retrieval is conducted at three depths—top-3, top-5, and top-10—to capture different levels of evidence concentration. For each retrieval depth, the framework derives category-specific maximum similarity, mean similarity, retrieval frequency, and an indicator for the diagnostic category associated with the highest-ranked evidence item. Retrieval entropy and concentration are also calculated to characterize the dispersion of supporting evidence.

The resulting retrieval representation therefore captures not only which diagnostic categories are supported by similar evidence but also whether that evidence is concentrated around a small set of alternatives or distributed across competing possibilities.

## Evidence Integration and Decision Generation

The final decision representation combines the lexical decision scores, semantic embeddings, retrieval-derived features at the three retrieval depths, and a limited set of structured characteristics, including note length, number of extracted keywords, age, and gender indicators.

The integration layer uses classifier chains because psychiatric diagnostic categories may exhibit systematic dependencies rather than functioning as independent outcomes. In a classifier chain, the estimated state of earlier diagnostic categories contributes information to subsequent classifications, thereby allowing the system to represent label dependencies within the decision process.

Because classifier-chain performance can depend on the ordering of the diagnostic categories, the framework employs seven classifier chains. Four use predefined label orders and three use randomized orders. Each chain uses class-balanced logistic regression as the underlying classifier. The category-level probability estimates generated by the seven chains are averaged to produce the final decision probabilities.

Diagnostic decisions are then generated using category-specific thresholds selected on the validation set. Thresholds are optimized through coordinate search to maximize validation Sum-F1. If no category exceeds its selected threshold, the category with the highest estimated probability is retained as a fallback. This specification constitutes the final Stacked Multichain Meta decision-support model.

The proposed architecture therefore does not rely on a single "expert." Instead, it combines sparse lexical signals, contextual semantic information, dynamically retrieved evidence, and interdependencies among decision categories. This multi-view structure is intended to support more robust auditing when the available evidence is incomplete or diagnostically ambiguous.

## Comparative Evaluation

The proposed framework is evaluated against several alternative decision models. Traditional machine-learning benchmarks include Logistic Regression, Naïve Bayes, and linear SVM. Neural sequence-generation benchmarks include BART and Longformer Encoder-Decoder. The analysis also examines progressively more structured integration mechanisms, including a Stacked Meta model, a single-chain Stacked Chain Meta model, and the final Stacked Multichain Meta model.

A risk-aware mixture-of-experts approach and an LLM-based reranking approach are included as additional alternatives for integrating heterogeneous information. The purpose of these comparisons is not merely to identify the highest-performing algorithm but to examine whether structured integration of complementary information sources provides value relative to conventional and alternative AI decision-support strategies.

## Overlap-Aware Audit Severity

Traditional model evaluation generally treats a decision as correct or incorrect. Such a binary distinction provides limited information in multilabel settings, where an AI recommendation may identify part of the relevant decision set while failing to reproduce it completely.

To capture this distinction, the study operationalizes audit severity according to the overlap between the documented diagnostic set and the AI-generated diagnostic set.

A **Low Audit Severity** case occurs when the two sets are identical and therefore represents exact agreement.

A **Moderate Audit Severity** case occurs when the sets differ but share at least one diagnostic category. These outcomes represent partial agreement: the AI system identifies diagnostically relevant information but does not reproduce the complete documented decision.

A **High Audit Severity** case occurs when there is no overlap between the two sets and therefore represents complete diagnostic disagreement.

This three-level structure translates prediction outcomes into an interpretable decision-support construct. From an organizational perspective, exact agreement, partial alignment, and complete disagreement imply different levels of audit attention and therefore provide more actionable information than binary accuracy alone.

## Diagnostic Ambiguity Analysis

A retrospective ambiguity analysis is conducted to identify regions of the decision space in which AI–reference disagreement is concentrated. For this analysis, the union of the documented and predicted diagnostic categories is examined for each test case.

Cases containing both F1 and F2 are assigned to the Substance–Psychosis (F1/F2) ambiguity region. Among remaining cases, those containing both F2 and F3 are assigned to Psychosis–Mood (F2/F3), followed by cases containing both F3 and F4, which are assigned to Mood–Anxiety (F3/F4). Remaining cases containing three or more categories are classified as Multi-Diagnostic, and all other records are categorized as Other.

The hierarchy ensures that each observation is assigned to one analytical group. Because both documented and predicted categories are used in constructing the groups, these categories should be interpreted as retrospective ambiguity regions associated with observed AI–reference disagreement, rather than as independently adjudicated clinical ambiguity labels.

The analysis compares Sum-F1, error rates, disjoint disagreement, and audit-risk levels across these regions to determine whether AI auditing failures exhibit a systematic rather than random structure.

## Post-Hoc Audit-Risk Assessment

Beyond the categorical audit-severity framework, this study develops a continuous post-hoc audit-risk index to characterize variation in audit difficulty across cases. The index integrates four sources of information: ambiguity structure, predictive uncertainty, retrieval uncertainty, and diagnostic complexity. Higher values indicate greater audit concern.

The ambiguity component captures the diagnostic region in which a case is located. Based on the retrospective ambiguity analysis, fixed analytical weights are assigned as follows: 1.00 for F1/F2 Substance–Psychosis ambiguity, 0.85 for Multi-Diagnostic ambiguity, 0.80 for F2/F3 Psychosis–Mood ambiguity, 0.55 for F3/F4 Mood–Anxiety ambiguity, and 0.15 for Other cases. These values are used as analytical weights rather than parameters estimated by the predictive model.

The prediction-uncertainty component is derived from the final multichain probability estimates and combines three indicators: probability entropy, maximum predicted probability, and the margin between the two highest-scoring diagnostic categories. It is calculated as:

$$U_{\text{pred},i} = 0.45H_{\text{pred},i} + 0.35\left(1 - P_{\text{max},i}\right) + 0.20(1 - M_i) \tag{2}$$

where $H_{\text{pred},i}$ denotes normalized probability entropy, $P_{\text{max},i}$ is the maximum predicted probability, and $M_i$ is the probability margin between the two highest-scoring diagnostic categories.

This formulation assigns higher uncertainty to cases in which the probability distribution is more dispersed, the strongest prediction has lower confidence, or competing diagnostic alternatives receive similar probability estimates.

The framework also accommodates a retrieval-uncertainty component, calculated from the dispersion and concentration of retrieval scores:

$$U_{\text{ret},i} = 0.65H_{\text{ret},i} + 0.35\left(1 - C_{\text{ret},i}\right) \tag{3}$$

where $H_{\text{ret},i}$ denotes retrieval entropy and $C_{\text{ret},i}$ denotes retrieval concentration.

However, case-level retrieval scores were not retained in the final Stacked Multichain prediction output. Accordingly, retrieval uncertainty assumes a neutral constant value in the reported post-hoc analysis and therefore does not affect the relative ranking of cases.

Two additional terms characterize the complexity of the diagnostic outcome. Output complexity reflects the number of diagnostic categories predicted by the model, while diagnostic complexity reflects the number of unique categories appearing in the combined documented and predicted diagnostic sets.

The overall audit-risk index is calculated as:

$$R_i = 0.35A_i + 0.25U_{\text{pred},i} + 0.20U_{\text{ret},i} + 0.10C_{\text{out},i} + 0.10C_{\text{diag},i} \tag{4}$$

where $A_i$ represents the ambiguity weight, $U_{\text{pred},i}$ represents prediction uncertainty, $U_{\text{ret},i}$ represents retrieval uncertainty, $C_{\text{out},i}$ represents output complexity, and $C_{\text{diag},i}$ represents diagnostic complexity.

The resulting score is bounded between 0 and 1, with higher values indicating greater post-hoc audit concern. Because the ambiguity and diagnostic-complexity components incorporate information from both documented and predicted diagnoses, the index is not interpreted as a prospective clinical-risk prediction. Instead, it serves as a retrospective auditing measure used to characterize cases associated with greater AI–reference disagreement and to evaluate whether limited audit resources can be concentrated on more difficult cases.

## Evaluation of Decision and Audit Performance

Predictive performance is evaluated using Sum-Precision, Sum-Recall, Sum-F1, Micro-Precision, Micro-Recall, Micro-F1, Macro-F1, and Hamming Loss. Sum-F1 serves as the principal criterion because it recognizes partial diagnostic agreement within a multilabel decision setting.

The auditing analysis extends conventional predictive evaluation in three ways. First, the distribution of Low, Moderate, and High Audit Severity is examined to quantify exact agreement, partial alignment, and complete disagreement. Second, performance is compared across the retrospective ambiguity regions to identify where audit failures are concentrated. Third, the continuous audit-risk index is evaluated according to its association with unreliable decisions.

Risk discrimination is assessed using ROC-AUC and Average Precision for distinguishing exact matches from non-exact outcomes, together with correlations between audit risk, Sum-F1, and prediction error. For descriptive analysis, the continuous risk distribution is partitioned at the 33rd and 66th percentiles into lower-, middle-, and upper-risk strata.

Finally, an audit-prioritization analysis evaluates the managerial usefulness of the risk measure. Test cases are ranked according to audit risk, and review budgets corresponding to the highest-risk 5%, 10%, 20%, 30%, and 40% of cases are examined. Error precision, error recall, and decision quality within each review budget indicate how effectively a limited auditing capacity could be directed toward cases exhibiting elevated AI–reference disagreement.

Taken together, the evaluation treats the proposed system as a decision-support and governance artifact rather than solely as a predictive classifier. The analysis therefore considers not only whether the system generates accurate recommendations, but also whether it provides information that can support differentiated oversight and more targeted allocation of auditing resources.

## EXPERIMENTAL RESULTS

### Effectiveness of Multi-View Auditing

**Table 1. Overall Predictive Performance**

| Model | Sum-F1 | Micro-F1 | Macro-F1 | Hamming Loss |
| --- | --- | --- | --- | --- |
| Logistic Regression | 74.34 | 76.21 | 67.48 | 0.0760 |
| Naïve Bayes | 59.26 | 61.56 | 33.61 | 0.1097 |
| SVM | 76.72 | 79.04 | **69.24** | 0.0655 |
| BART | 43.96 | 44.14 | 10.56 | 0.1883 |
| LED | 50.99 | 53.70 | 32.84 | 0.1727 |
| Risk-Aware MoE | 72.36 | 73.83 | 56.84 | 0.0861 |
| LLM Reranker | 41.99 | 45.15 | 26.22 | 0.2040 |
| Stacked Meta | 76.44 | 79.09 | 69.22 | **0.0645** |
| Stacked Chain Meta | 77.12 | 79.18 | 69.12 | 0.0658 |
| **Stacked Multichain Meta** | **77.52** | **79.39** | 69.07 | 0.0657 |

Table 1 reports the predictive performance of all baseline and proposed approaches. Traditional machine learning methods demonstrated strong performance on the psychiatric auditing task, with SVM achieving a Sum-F1 score of 76.72 and a Micro-F1 score of 79.04. In contrast, sequence generation models, including BART (Lewis et al., 2020) and LED (Beltagy et al., 2020), substantially underperformed the sparse-feature approaches, suggesting that the dataset contains strong lexical signals that are effectively captured by traditional text classification methods.

Among the evaluated approaches, the Stacked Multichain Meta model achieved the highest Sum-F1 (77.52) and Micro-F1 (79.39). SVM achieved the highest Macro-F1 (69.24), while Stacked Meta produced the lowest Hamming Loss (0.0645). These results indicate that structured multi-view integration provides competitive performance across multiple evaluation criteria, with the strongest gains observed for Sum-F1 and Micro-F1.

Although the improvement over the strongest baseline was modest, the results demonstrate that integrating lexical, semantic, and retrieval-based evidence provides consistent benefits. These findings suggest that heterogeneous evidence views capture complementary information and collectively improve auditing reliability in diagnostically complex situations.

These findings provide support for RQ2 by demonstrating that multi-view evidence integration improves auditing performance relative to individual evidence views.

## Diagnostic Ambiguity and Audit Reliability

To examine whether AI auditing failures are associated with diagnostic ambiguity, cases were grouped into clinically meaningful ambiguity categories characterized by overlapping symptoms and competing diagnostic interpretations, shown in Table 2.

**Table 2. Auditing Performance Across Ambiguity Groups**

| Ambiguity Group | N | Sum-F1 | Error Rate | Mean Risk |
| --- | --- | --- | --- | --- |
| F1/F2 Substance–Psychosis | 484 | 38.7 | 93.6 | 0.652 |
| Multi-Diagnostic | 351 | 59.9 | 68.4 | 0.615 |
| F2/F3 Psychosis–Mood | 278 | 60.1 | 66.9 | 0.589 |
| F3/F4 Mood–Anxiety | 1,072 | 80.1 | 40.9 | 0.501 |
| Other | 2,665 | 87.7 | 19.7 | 0.259 |

The results reveal substantial differences across ambiguity groups. The F1/F2 substance–psychosis category exhibited the lowest performance (Sum-F1 = 38.7) and the highest error rate (93.6), followed by multi-diagnostic and F2/F3 psychosis–mood overlap cases. In contrast, diagnostically distinct cases achieved substantially higher performance (Sum-F1 = 87.7) and a much lower error rate (19.7).

A similar pattern was observed for risk scores. Ambiguity groups associated with lower performance consistently received higher risk estimates, whereas diagnostically distinct cases exhibited the lowest risk levels. These findings suggest that audit failures are concentrated within ambiguity regions rather than occurring randomly throughout the diagnostic space.

From a governance perspective, the results indicate that ambiguity is a major driver of audit risk. Consequently, review resources should be prioritized toward high-ambiguity regions, particularly substance–psychosis and psychosis–mood overlap cases, where prediction failures are most likely to occur.

These results support RQ1 by showing that audit failures are concentrated within diagnostically ambiguous regions.

### 5.3 Audit Severity and Risk Assessment

To move beyond binary notions of correctness, this study employed an overlap-aware audit severity framework that evaluates the degree of agreement between predicted and observed diagnoses. Table 3 summarizes the distribution of audit outcomes.

The results indicate that 62.0% of predictions achieved exact agreement with the documented diagnosis, while an additional 24.5% achieved partial agreement. Only 13.5% of cases resulted in complete diagnostic disagreement. Collectively, approximately 86.5% of predictions achieved at least partial diagnostic alignment, suggesting that audit reliability exists on a continuum rather than as a binary outcome.

**Table 3. Audit Severity Distribution**

| Overlap Type | N | Share (%) | Sum-F1 | Mean Risk |
| --- | --- | --- | --- | --- |
| Exact Agreement | 3,009 | 62.0 | 100.0 | 0.333 |
| Partial Overlap | 1,186 | 24.5 | 63.3 | 0.519 |
| Disjoint Prediction | 655 | 13.5 | 0.0 | 0.465 |

To evaluate whether uncertainty estimates can support auditing decisions, cases were further grouped into risk tiers. A clear relationship emerged between risk and performance: high-risk cases exhibited substantially lower predictive performance and higher error rates than low-risk cases. Audit prioritization analysis further demonstrated that reviewing only the top 5% highest-risk cases achieved an error precision of 89.7%, indicating that nearly nine out of ten reviewed cases contained prediction failures.

These findings suggest that ambiguity-aware risk assessment can effectively identify unreliable predictions and support efficient allocation of auditing resources. From a governance perspective, the proposed framework provides a practical mechanism for prioritizing human review and improving oversight of AI-assisted decision systems.

These findings support RQ3 by demonstrating that audit severity and risk assessment can effectively guide audit prioritization.

## DISCUSSION

This study investigated how AI auditing can be improved in decision environments characterized by ambiguity and overlapping categories. The results indicate that diagnostic ambiguity is a primary source of audit unreliability. Audit failures were concentrated within a small number of ambiguity regions, particularly substance–psychosis and psychosis–mood overlap cases, while diagnostically distinct cases exhibited substantially higher reliability. These findings suggest that understanding where ambiguity occurs may be as important as improving predictive performance.

The proposed multi-view auditing framework demonstrated that integrating lexical, semantic, and retrieval-based evidence can improve auditing robustness in diagnostically complex situations. More importantly, the results showed that audit reliability varies systematically across ambiguity regions, indicating that prediction errors are not randomly distributed throughout the diagnostic space. This finding supports the view that AI auditing should focus not only on accuracy but also on identifying conditions under which AI systems are most likely to fail.

The study further contributes to AI governance research through the introduction of overlap-aware audit severity and risk assessment mechanisms. By distinguishing between exact agreement, partial agreement, and complete disagreement, the framework provides a more nuanced assessment of reliability than conventional binary evaluation approaches. The risk assessment component further enables targeted audit prioritization by identifying cases that warrant additional review.

From a governance perspective, the findings suggest that oversight resources should be allocated according to ambiguity and risk rather than applied uniformly across all decisions. Although evaluated within psychiatric diagnosis validation, the proposed framework has broader applicability to AI-assisted decision environments characterized by uncertainty, competing interpretations, and high-stakes outcomes.

This study has several limitations. First, the empirical analysis is based on a single psychiatric EHR dataset, and the observed ambiguity structure may reflect dataset-specific diagnostic prevalence and documentation practices. External validation across healthcare systems and patient populations is therefore needed. Second, the ambiguity regions are operationalized retrospectively using documented and predicted diagnostic categories and should not be interpreted as independently adjudicated clinical ambiguity labels. Third, documented diagnoses serve as the reference standard and may themselves contain coding or documentation errors. Fourth, the reported audit-risk index is a post-hoc auditing measure rather than a prospective clinical-risk model and is intended to support review prioritization rather than autonomous diagnosis or treatment. Finally, the applicability of the framework to domains such as financial auditing, compliance monitoring, and fraud detection requires separate empirical validation.

## CONCLUSION

This study proposed an ambiguity-aware AI auditing framework for psychiatric diagnosis validation. The framework integrates multiple evidence perspectives and introduces overlap-aware audit severity and risk assessment mechanisms to support auditing and governance decisions.

The findings demonstrate that diagnostic ambiguity is a major driver of audit unreliability and that prediction failures are concentrated within a small number of clinically meaningful ambiguity regions. The results further show that risk-based auditing can effectively identify unreliable predictions and support more targeted allocation of review resources.

The primary contribution of this study is the shift from evaluating AI systems solely according to predictive accuracy toward evaluating ambiguity, uncertainty, and audit risk. By linking diagnostic ambiguity to audit severity and governance decisions, the proposed framework provides a practical mechanism for supporting trustworthy AI deployment and human oversight.

Although the framework was evaluated using psychiatric diagnosis data, the underlying principles are applicable to a broader range of AI-assisted decision environments, including financial auditing, compliance monitoring, fraud detection, and strategic risk assessment. Future research may explore how ambiguity-aware auditing can be adapted to other organizational contexts and integrated into emerging AI governance practices.